%% file: acl_latex.tex
\documentclass[11pt]{article}

\usepackage[preprint]{acl}

\usepackage{enumitem}
\usepackage{booktabs}
\usepackage{tabularx}
\usepackage{booktabs}
\usepackage{siunitx}
\usepackage{enumitem}
\usepackage{linguex}
\usepackage{subcaption}
\usepackage[most]{tcolorbox}
\usepackage{ulem}
\usepackage{cleveref}
\usepackage{float}
\usepackage{tikz}
\usetikzlibrary{calc}
\usepackage{adjustbox}
\usepackage{multirow}

\usepackage{times}
\usepackage{latexsym}

\usepackage[T1]{fontenc}

\usepackage[utf8]{inputenc}

\usepackage{microtype}

\usepackage{inconsolata}

\usepackage{graphicx}

\title{Meaning Changes: Creating French Corpora of Discourse Connectives and Relations across Genres}

\author{
 \textbf{Fatou Sow\textsuperscript{1,2}},
 \textbf{Yannick Toussaint\textsuperscript{1}},
 \textbf{Mathieu Constant\textsuperscript{2}}
\\
\\
 \textsuperscript{1}LORIA, Université de Lorraine, CNRS, LORIA, F-54000 Nancy, France \\
 \textsuperscript{2}ATILF, Université de Lorraine, CNRS, F-54000 Nancy, France
\\
 \small{
    \texttt{\{fatou.sow, yannick.toussaint\}@loria.fr, mathieu.constant@univ-lorraine.fr}
 }
}

\begin{document}
\maketitle
\begin{abstract}

Discourse connectives indicate relations between units but their interpretation can vary across contexts and genres. Existing discourse annotated resources are predominantly based on written and journalistic data, limiting the study of connective meaning in other types of discourse. We introduce two French corpora annotated with discourse connectives and their relations: one based on newspaper articles from \textit{Le Monde} and \textit{Le Monde Diplomatique}, and one based on online discussions from \textit{Wikiconflit} and mainly \textit{Reddit}. Both datasets include monosemous connectives and disambiguated occurrences of polysemous connectives. We describe the annotation protocol, analyze the linguistic properties of the resulting resources and evaluate Large Language Models (LLMs) on relation classification in context.
\end{abstract}

\section{Introduction}
Discourse processing studies how discourse units relate to one another and relies on linguistic cues, such as connectives which express the relations between these units. Existing corpora represent discourse structure through different annotation frameworks and in addition to supporting linguistic analysis, they supply the data needed to train and evaluate models for the automatic identification of connectives and discourse relations.

\hfill

For French, the ANNODIS corpus \cite{pery2011corpus} annotates discourse units and relations while the datasets introduced by \citet{sow-etal-2026-relex} associate connectives with their contextual relations in newspaper articles and forum comments. However, available corpora either annotate relations without systematically linking them to connectives or mainly cover monosemous connectives, which express a single relation. Polysemous connectives, whose interpretation varies with context, remain less extensively covered. Therefore, manually disambiguated French data are still needed to study these uses and compare connective meaning across genres.

\hfill

We introduce two manually annotated French corpora of discourse connectives and their relations, with 1,521 instances from \textit{Le Monde} and \textit{Le Monde Diplomatique} newspaper articles and 1,458 from online comments on \textit{Wikiconflit} and primarily \textit{Reddit}.

\hfill

Our main contributions are:
\begin{itemize}[label={-}, nosep]
    \item Two manually validated French corpora with contextual relation annotations for monosemous and polysemous connectives across two genres.
    \item A linguistic analysis of connective meanings and relation distributions.
    \item An evaluation of Large Language Models for discourse relation classification.
\end{itemize}

\section{Related Work}

Corpora rely on different frameworks to represent discourse structure. A major resource is the English Penn Discourse Treebank (PDTB) \cite{miltsakaki-etal-2004-penn} which identifies discourse connectives, the relations they express, and their arguments. Its annotation framework has been adapted to other languages, including Thai \cite{10.1162/tacl_a_00650} and Czech \cite{mirovsky2026presenting} and has also been used to study connective meaning across languages. In particular, \citet{zufferey2017annotating} annotated connectives and their discourse relations in parallel corpora, including French connectives. However, this study is limited to four newspaper articles.

\hfill

Other resources rely on Rhetorical Structure Theory (RST) \cite{mann} or Segmented Discourse Representation Theory (SDRT) \cite{inbook}. The English RST Discourse Treebank (RST-DT)\footnote{\url{https://catalog.ldc.upenn.edu/LDC2002T07}} represents discourse according to RST while the French ANNODIS corpus \cite{pery2011corpus} includes annotations of elementary discourse units and discourse relations based on SDRT. These frameworks focus on relations between discourse units rather than treating connectives as the starting point for annotation. Consequently, these corpora do not necessarily provide explicit annotations linking individual connectives to the relations they express in context.

\hfill

These resources enable the training and evaluation of models for discourse analysis. For instance, \citet{lin2014pdtb} use the PDTB to develop a discourse parser while the DISRPT shared tasks \cite{braud-etal-2025-disrpt} rely on annotated corpora for discourse unit segmentation, connective detection and relation classification tasks. The resulting models are therefore constrained by the datasets as their annotations shape the discourse phenomena they aim to identify. For French, \citet{sow-etal-2026-relex} introduce Relex, a model that predicts the discourse relation expressed by a given connective in context. However, its quantitative evaluation focuses on monosemous connectives, leaving a need for manually validated data to evaluate the disambiguation of polysemous connectives.

\hfill

Most available discourse annotated corpora rely on written and often journalistic texts. The PDTB and RST-DT contain mainly newspaper texts while ANNODIS includes newspapers and Wikipedia pages. Other resources apply the PDTB framework to annotate connectives and discourse relations in different genres, including transcripts of spoken Turkish \cite{demirsahin-zeyrek-2014-annotating}, a multilingual corpus of TED talks \cite{zeyrek2018multilingual}, and English Twitter conversations \cite{scheffler-etal-2019-annotating}. On the other hand, \citet{asher-etal-2016-discourse} annotate discourse relations and discourse units in English chats from an online game, without annotating connectives.

\hfill

Resources based on the PDTB approach propose contextual annotations of connectives and discourse relations across several languages and genres. In French, however, such annotations remain limited. Existing resources either annotate discourse relations without systematically linking them to connectives in context, or provide mappings of connectives and relations with limited coverage of polysemous connectives. This makes it difficult to study how the relation expressed by a connective varies depending on its context. In addition, few French resources allow this variation to be compared across genres. In this context, our study addresses this gap through manual annotation of monosemous and polysemous connectives and their contextual relations across two genres.

\section{Resources}

The goal of this work is to manually annotate the relation expressed by French connectives in different instances. Therefore, we use the datasets presented in \citet{sow-etal-2026-relex}: the \textit{Le Monde} and \textit{Le Monde Diplomatique} press corpora, as well as a corpus of comments from the \textit{Wikiconflit} forum. An expert in linguistics used automata to annotate these datasets for discourse markers, including connectives and enunciative particles. In addition, a dataset of comments from the social media platform \textit{Reddit} underwent the same annotation process. We use these resources to create two corpora, one containing newspaper texts and the other online forum comments, both annotated for connectives.

\hfill

Another resource we use is the French lexicon LEXCONN \cite{roze2012lexconn} which lists discourse connectives and the relations they can express. LEXCONN identifies 29 relations, mainly drawn from SDRT but also including relations from RST and relations created for the lexicon. Four of these labels consist of relation pairs: \textit{flashback,explanation}, \textit{narration,result}, \textit{goal,condition}, and \textit{goal,result}. These paired labels are associated with 10 connectives. Since our objective is to assign a single relation to each occurrence during annotation, we exclude these labels and their associated connectives. Finally, following \citet{sow-etal-2026-relex}, we merge the LEXCONN relations \textit{Opposition} and \textit{Concession} under the label \textit{Concession}, as both involve a violation of expectations. We retain the other distinctions in the lexicon, resulting in an annotation scheme with 24 relations. Using this set of relations, we match the connective forms identified in the corpora to their LEXCONN entries and retrieve the possible relations for each form. This process allowed us to extract 515,351 connective occurrences in context from the press corpora and 2,061,238 from the comment corpora.

\hfill
 
In selecting instances for annotation, our goal was to represent both frequent and rare connectives and include a range of connectives for each discourse relation. We also selected the same number of candidate instances from each corpus to facilitate comparison between the press and comment data. Moreover, this sampling strategy helps prevent the results from being dominated by a few frequent connectives. The resulting annotated datasets are therefore not intended to reproduce the natural frequency distribution of connectives. The BEL-RL-fr dataset \cite{ollinger:hal-05586346} sets a precedent for using manually selected examples whose distribution does not reflect natural linguistic frequencies; its examples were selected to illustrate lexical senses.

\hfill

Across the two corpora combined, we selected a total of 3,896 candidate instances for annotation, to cover each selected discourse relation and include both frequent and rare connective types. This total was accumulated across the annotation phases described in Section \ref{plan:annotation_protocol}. The final datasets contain fewer instances because some candidates were not connectives or could not be disambiguated. For each discourse relation, we aimed to distribute the sample evenly across connective types so that frequent connectives would not dominate. Occurrences were selected randomly, excluding those already annotated in previous phases. When a connective had too few occurrences, we selected all available instances and distributed the remaining places among the other connectives. 

\section{Annotation Protocol}
\label{plan:annotation_protocol}

\begin{figure}[t]
    \centering
    \includegraphics[width=\columnwidth]{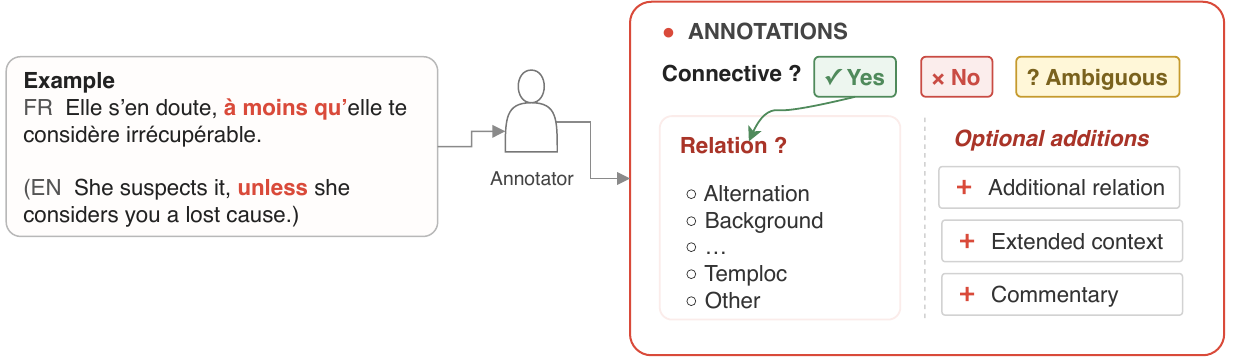}
    \caption{Overview of the discourse annotation workflow.}
    \label{fig:annotation-workflow}
\end{figure}

Two annotators processed the corpora, by first identifying connectives and then disambiguating their relations. Since the connectives had been semi-automatically identified, the annotators first verified whether each was indeed a connective. They then selected the relation it expressed from the 24 LEXCONN relations. The label \textit{Other} was also added for cases in which the relation could not be identified, was ambiguous, or fell outside the list of relations. To reduce the cognitive load of choosing among 25 labels, we displayed the relation or set of relations associated with each connective in LEXCONN. Annotators could nevertheless select a relation outside the proposed set.

\hfill

For connective identification, the annotators followed the French Discourse Treebank annotation guide \cite{steinlin-etal-2015-fdtb1} and  the annotation manual by \citet{muller2012manuel}, for the definitions of SDRT relations. They also consulted LEXCONN for information relevant to disambiguating certain connectives.

\hfill

Annotation took place in several phases, each combining independent work with meetings to discuss and resolve disagreements. The datasets were then updated with the agreed annotations after each phase. This process allowed the annotators to align their understanding of the guidelines and progressively adjust the task. In particular, the initial phase involved 70 examples containing both monosemous and polysemous connectives and led to the addition of two annotation elements which are an extended context and a supplementary relation. When the text accompanying an instance was insufficient for disambiguation, annotators consulted a wider context and recorded it alongside their annotation. They added extended context for 447 examples in the press corpus and 406 in the comment corpus. In parallel, the \textit{Supplementary relation} category allows annotators to indicate another relation that the connective could express alongside the main one. They identified 78 supplementary relations in the press corpus and 72 in the comment corpus. 

\hfill

Overall, the annotation process included the initial phase, four phases for polysemous connectives, and one for monosemous connectives. The focus was on polysemous connectives because their relations require contextual disambiguation while adding a monosemous sample to cover both types of connectives. Figure~\ref{fig:annotation-workflow} illustrates this process.

\input{tab/accord_inter_ann}

\hfill

Table~\ref{tab:iaa-summary} summarizes inter-annotator agreement for monosemous and polysemous connectives. For polysemous connectives, we report means weighted by sample size across the four annotation phases, while the monosemous results correspond to a single phase. We calculated agreement for relation identification only on instances that both annotators identified as connectives. Table~\ref{tab:iaa-detailed} in Appendix~\ref{app:annotation-agreement} details the results for each phase and corpus.

\hfill

During the initial phase, the annotators achieved a Cohen's $\kappa$ of 0.322 with 72.9\% observed agreement for connective identification and a Cohen's $\kappa$ of 0.627 with 66.67\% observed agreement for relation identification. Discussions revealed that the novice annotator had difficulty applying the connective identification rules. The annotators clarified these criteria with the help of the annotator with prior knowledge of the field. Subsequent phases showed higher agreement for connective identification. Across all phases, both annotators predominantly assigned the label \textit{Yes} (see Appendix~\ref{app:annotation-agreement}), which is expected because the candidate connectives had already been identified by the automata rather than sampled from arbitrary text spans. Since both annotators frequently chose the same label, some agreement was already expected from their label frequencies. Cohen's $\kappa$ measures agreement beyond this expectation and is therefore lower than observed agreement.

\hfill

Relation identification showed higher agreement for monosemous connectives, with $\kappa$ scores of 0.872 in the comment corpus and 0.885 in the press corpus, compared with weighted means of 0.629 and 0.661 for polysemous connectives. However, the agreement for polysemous connectives remains reasonable given the difficulty of distinguishing among 25 labels and interpreting connective meaning in context. Finally, the difference between monosemous and polysemous instances highlights the challenge of disambiguating polysemous usages, even when both annotators agree on their connective status.

\hfill

In summary, we used a multi-phase protocol for each corpus. Annotators validated each connective in context, identified the relation it expressed, and, where applicable, indicated a supplementary relation and provided extended context. In total, 1,521 candidate instances in the press corpus and 1,458 in the comment corpus were validated as connectives and assigned their main discourse relation.

\section{Corpora study}

\input{tab/disambiguated_stats}

Table~\ref{tab:relation-distribution} shows the distribution of relations and connective types for validated connectives whose relation was identified. 

\hfill

Overall, the distribution is comparable across the two corpora, with \textit{Concession} and \textit{Narration} being the most frequently annotated relations. However, \textit{Rephrasing} is substantially less frequent in the press corpus, with 2 instances compared to 19 in the comment corpus, despite the same set of connectives being associated with this relation. This difference is partly explained by the polysemy of connectives, which are frequently assigned another relation in the press corpus. For instance, \textit{en tout cas} (in any case) mainly expresses \textit{Detachment} rather than \textit{Rephrasing} while the connective \textit{enfin} whose contextual meanings include \textit{finally}, \textit{well}, and \textit{I mean} has more non-discursive uses. The higher frequency of \textit{Rephrasing} in comments may also reflect the more spontaneous and informal nature of this genre, where speakers can reformulate or adjust previously expressed content.

\hfill

Another difference between the two corpora concerns the length of the instances. The annotated contexts are longer in the press corpus, with a median of 75 tokens compared to 62 in the comment corpus. This difference is consistent with the structure of the two genres as forum comments tend to convey shorter messages whereas newspaper articles generally develop information over longer passages. The corpora also differ in their explanatory relations as \textit{Explanation}, which relates events or situations, is more frequent in the press corpus, while \textit{Explanation*}, which applies to speech acts, is more frequent in comments. This contrast suggests a difference in the uses of explanatory connectives across the genres.

\hfill

The limited context available for comments can also make annotation more difficult. Comments sometimes refer to previous messages or replies that are absent from the corpus, while in other cases, the immediate left context of the connective is missing. Consequently, 65 candidate connectives remain ambiguous in the comment corpus compared to 26 in the press corpus. The same issue affects relation identification with 120 comment instances assigned \textit{Other}, compared to 47 in the press corpus. Most of these cases result from insufficient context. However, in 9 instances (6 in comments and 3 in press), \textit{Other} corresponds instead to \textit{Manner}, a PDTB relation absent from our relation set and expressed through \textit{en} (by). These examples are presented in Appendix \ref{app:manner}.

\hfill

Beyond these contextual limitations, semantically similar discourse relations also present challenges during annotation. In both corpora, the most recurrent difficulty concerns \textit{Explanation} and \textit{Explanation*}, particularly for \textit{parce que} (because), which can express either relation depending on its semantic or pragmatic interpretation. A similar problem arises for \textit{Narration} and \textit{Background-inverse}, as both involve the sequential organization of events. Not all disagreements, however, involve closely related relations. Annotators also occasionally disagree between \textit{Background} and \textit{Contrast}, which belong to different relation categories. Differences also appear alongside these patterns shared by both corpora. In the press corpus, disagreements between \textit{Background} and \textit{Temploc} (Temporal Localization) occur more frequently, whereas comments show more cases involving \textit{Narration} and \textit{Continuation}. 

\hfill

Finally, manual annotation revealed uses outside the set of relations associated with each connective in LEXCONN. We identified 65 such instances in each corpus. These cases differ in their degree of semantic variation. Some remain within the same broad relation category: \textit{tandis que} (while), for instance, can express \textit{Parallel} rather than \textit{Contrast}, both belonging to the comparison category. Similarly, several uses of \textit{de fait} \textit{(indeed)}, that can express \textit{Explanation*} or \textit{Evidence}, remain within the causal category, notably \textit{Result} and \textit{Result*}. Other connectives show variation across relation categories. This is particularly the case for \textit{tout compte fait} (all things considered), as well as \textit{au bout du compte} (in the end) and \textit{en d'autres termes} (in other words). However, the relation may also depend on a larger construction or discourse context. For example, the \textit{Continuation} uses of \textit{mais} (but) occur in the construction \textit{mais aussi} (but also), while one occurrence of \textit{mais} annotated as \textit{Commentary} in the press corpus appears within reported dialogue. These examples illustrate that the relations associated with a connective in a lexicon do not necessarily cover all of its attested uses in context.

\hfill

Overall, the analysis shows that connective interpretation cannot be reduced to a fixed mapping between lexical forms and discourse relations. The relation expressed by a connective depends on its local and extended discourse context, may vary across genres, and can also be shaped by larger constructions. These findings motivate the need for contextually disambiguated connective annotations and provide a basis for evaluating whether computational models can capture such variation.

\section{Experiments}

In addition to studying connective use across genres, we use the annotated corpora to evaluate discourse relation identification in context. We formulate this evaluation as a prediction task in which a model receives a connective occurrence, its context and the relation list selected for each corpus and predicts the relation expressed in that occurrence. Particularly, we investigate two questions. First, we study how accurately models can identify the contextual relation given a set of relations. Second, we study whether additionally supplying the connective’s associated relation range from LEXCONN improves prediction. 

\hfill

We report the evaluation on the press and comment corpora. However, we exclude instances annotated as \textit{Temporal} from both corpora and as \textit{Rephrasing} from the press corpus as these classes contain too few instances for a reliable evaluation. Therefore, we evaluate 22 classes for the press corpus and 23 classes for the comment corpus, while all 24 relation labels remain available for prediction.

\subsection{Evaluation setup}

\input{tab/llm_report}

We evaluate four open-weight models: DeepSeek-V4-Flash-0731 \cite{deepseekai2026deepseekv4}, Gemma-4-31B-IT \cite{gemmateam2026gemma4}, GPT-OSS-120B \cite{openai2025gptoss120bgptoss20bmodel} and Mistral-Small-3.2-24B-Instruct-2506 \footnote{\url{https://huggingface.co/mistralai/Mistral-Small-3.2-24B-Instruct-2506}}. The selected models represent four model families, allowing us to compare performance across different systems. Each prompt was submitted to each model through Albert API \footnote{\url{https://guides.ia.numerique.gouv.fr/albert-api}} with a temperature of 0 to minimize sampling variability. Requests specified a strict JSON schema restricted to the predefined list of relations.

\hfill

For each annotated occurrence, we construct a prompt in French containing the connective, its sentence context, and the complete list of discourse relations. The connective is isolated between tags to identify the target occurrence and the model is instructed to predict a single relation label. We compare two zero-shot conditions. In the baseline condition, the prompt contains no information about the relations associated with the connective. In the augmented condition, we additionally include the relations associated with the connective in LEXCONN, without restricting the possible predictions. The complete relation set remains available in both conditions, allowing the model to predict a relation outside the LEXCONN set. Appendix \ref{app:prompts} contains the complete prompts used in both conditions.

\subsection{Results and analysis}

Table \ref{tab:model-results} shows the macro-average performance of the models. Across both corpora, Gemma achieves the highest F1 scores in the baseline condition, while Mistral records the lowest. With relation information, DeepSeek performs best across all three metrics, whereas GPT-OSS obtains the lowest scores. Adding lexical information changes the F1 ranking of the models, but within each condition, their ranking is the same in the comment and press corpora.

\hfill

\noindent \textbf{Fine-grained relation confusions}: In the baseline condition, we observed recurring difficulties in distinguishing semantically related discourse relations. All four models classify instances of \textit{Explanation*} as \textit{Explanation}, although their most frequent errors differ. Temporal relations also present difficulties. All four models mainly classify \textit{Narration} as \textit{Temporal} in both corpora, while predictions for \textit{Background-inverse} include \textit{Temporal}, \textit{Narration}, and \textit{Contrast}. However, the frequent prediction of \textit{Temporal} requires caution. This label appears for one connective in LEXCONN but corresponds to a broad temporal class in the PDTB rather than a specific SDRT relation. Since the prompts contain labels without definitions, models may interpret it as including several temporal relations. These predictions may therefore reflect differences in label granularity as well as difficulties in contextual interpretation. Other errors, particularly those involving \textit{Explanation},\textit{Explanation*} and \textit{Narration},\textit{Background-inverse}, reflect the annotation disagreements discussed in the corpus study, suggesting that some distinctions within causal and sequential relations remain challenging for both models and human annotators.

\hfill

However, semantic proximity does not explain all errors. DeepSeek frequently predicts \textit{Elaboration} for \textit{Continuation}, Mistral predicts \textit{Concession} for \textit{Alternation}, and GPT-OSS predicts \textit{Alternation} for \textit{Elaboration}. In the baseline condition, none of the models correctly predicts \textit{Background-inverse} or \textit{Result*} in either corpus and all fail to recognize \textit{Flashback} in the comment corpus. While these difficulties are largely shared across corpora, the most frequent incorrect label sometimes differs. For example, DeepSeek mainly classifies \textit{Background-inverse} as \textit{Contrast} in the comment corpus, but as \textit{Temporal} in the press corpus. These errors reflect difficulties with fine-grained distinctions as well as patterns of incorrect predictions that vary across models and corpora.

\hfill

\begin{figure*}[t]
    \centering
    \includegraphics[width=\textwidth]{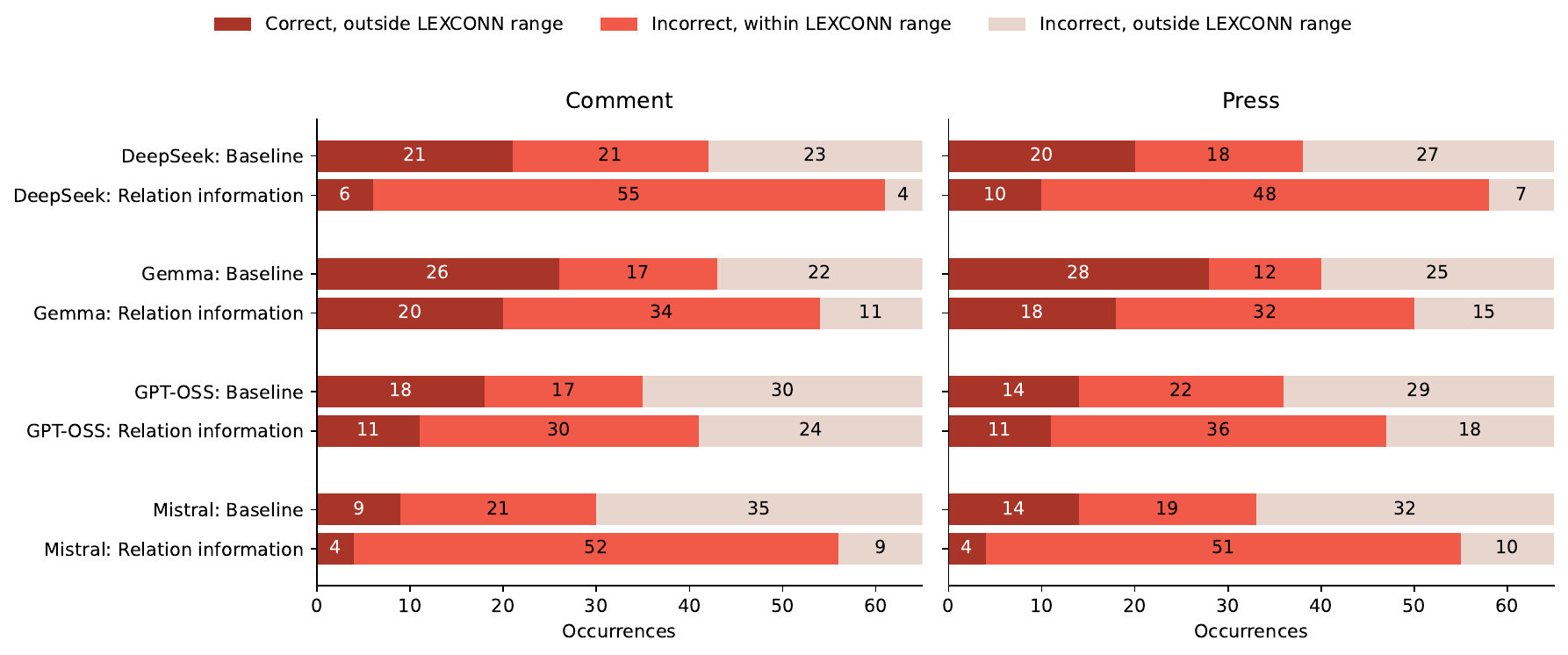}
    \caption{Prediction outcomes for the 65 occurrences in each corpus whose gold relation falls outside the connective's LEXCONN relation range. Paired bars compare the baseline condition with the condition using relation information. Each bar distinguishes correct predictions, incorrect predictions within the range and incorrect predictions outside it. 
    }
    \label{fig:outliers}
\end{figure*}

\noindent \textbf{Benefits and limits of relation information:} Adding relation information from LEXCONN improves overall performance for all four models in both corpora, as shown in Table~\ref{tab:model-results}. However, this does not eliminate confusion between related interpretations. \textit{Explanation*} remains frequently classified as \textit{Explanation}, while \textit{Narration} is often assigned to \textit{Temploc}, particularly by DeepSeek, Gemma, and Mistral. Predictions of \textit{Temporal} decrease substantially for these three models, while GPT-OSS retains a strong tendency to predict this label for \textit{Background} and \textit{Narration}. Supplementary information therefore reduces several errors without consistently resolving finer semantic distinctions.

\hfill

However, this improvement does not extend to occurrences whose gold relation falls outside the LEXCONN relation range, as shown in Figure~\ref{fig:outliers}. For example, DeepSeek's macro-F1 in the comment corpus increases from 0.34 to 0.70, while its correct predictions on these occurrences decrease from 21 to 6 out of 65. With relation information, the model more frequently selects an incorrect relation within the proposed LEXCONN relations. The same tendency appears across all models and both corpora. These observations suggest that relation information improves overall performance but can also reinforce lexical expectations at the expense of contextual interpretation when the gold relation falls outside the given range. Model performance therefore reflects a trade-off between the overall benefit of relation information and the ability to identify relations beyond lexical expectations.

\section{Conclusion}

From existing French resources such as datasets from online forums and newspapers annotated for connectives and LEXCONN that maps the relations expressed by connectives, we introduce two manually annotated French corpora identifying connectives and the discourse relations they express in context. The corpora contain 1,458 instances from online comments and 1,521 from newspaper articles, covering both monosemous and polysemous connectives. 

\hfill

Our analysis of the resulting corpora reveals shared difficulties in distinguishing semantically similar relations and identifies uses outside the relations listed in LEXCONN. Some differences can also be noted, as the corpora also differ in context length and in the distribution of certain relations.

\hfill

We also evaluated four LLMs to assess how accurately they identify discourse relations in context and whether adding the relations associated with each connective in LEXCONN improves prediction. The results show that the task remains challenging, particularly for fine-grained distinctions that also lead to disagreements between human annotators. Adding relation information considerably improves overall performance across both corpora. However, it reduces accuracy when the contextual relation falls outside the supplied range, suggesting that lexical information can reinforce expectations at the expense of contextual interpretation. 

\hfill

As our evaluation analyses model predictions under zero-shot prompting conditions, future work could extend this analysis through probing to investigate how LLMs represent discourse relations and how lexical information affects their interpretation of connectives in context.

\section*{Limitations}

Some comment instances refer to messages or replies absent from the source data. Consulting a wider context cannot always recover this information, leaving certain occurrences unresolved. Our corpora therefore retain contextual limitations inherited from the available texts and those instances are not included in the final version of the corpora.

\hfill

Our evaluation considers four LLMs under two zero-shot prompting conditions. The prompts contain relation labels without definitions, which may contribute to predictions involving differences in label granularity, particularly \textit{Temporal}. Further experiments with explicit definitions and alternative prompts are needed to distinguish these effects from difficulties in contextual interpretation.

\section*{Ethical considerations}

The annotators received financial compensation and the corpora are anonymized. Some texts contain potentially offensive or problematic content, particularly in the comment corpus and their inclusion does not imply endorsement by the authors. The datasets are available upon request, to limit exposure to automated collection and reduce the risk of contamination through their inclusion in LLM training data.



\bibliography{custom}

\input{appendix}

\end{document}

%% file: tab/accord_inter_ann.tex
\begin{table}[t]
\centering
\small
\setlength{\tabcolsep}{5pt}
\begin{tabular}{llcccc}
\toprule
& & \multicolumn{2}{c}{Connective}
  & \multicolumn{2}{c}{Relation} \\
\cmidrule(lr){3-4} \cmidrule(lr){5-6}
Type & Corpus & $\kappa$ & Agr. & $\kappa$ & Agr. \\
\midrule
Poly & Comment & 0.584 & 85.93 & 0.629 & 65.67 \\
     & Press   & 0.695 & 91.14 & 0.661 & 68.57 \\
\midrule
Mono & Comment & 0.604 & 91.23 & 0.872 & 88.10 \\
     & Press   & 0.691 & 91.81 & 0.885 & 89.37 \\
\bottomrule
\end{tabular}
\caption{Support-weighted mean inter-annotator agreement across annotation samples. 
Polysemous values are weighted across Polysemous samples 1--4 according to sample support. The Monosemous values correspond to the single monosemous sample. Agreement is reported as a percentage. The initial phase, which combines Comment and Press data, is reported separately.}
\label{tab:iaa-summary}
\end{table}

%% file: tab/disambiguated_stats.tex
\begin{table*}[t]
\centering
\small
\setlength{\tabcolsep}{4.5pt}
\begin{tabular}{lrrrrrrrr}
\toprule
& \multicolumn{4}{c}{Comment}
& \multicolumn{4}{c}{Press} \\
\cmidrule(lr){2-5} \cmidrule(lr){6-9}
& \multicolumn{2}{c}{Poly.}
& \multicolumn{2}{c}{Mono.}
& \multicolumn{2}{c}{Poly.}
& \multicolumn{2}{c}{Mono.} \\
\cmidrule(lr){2-3} \cmidrule(lr){4-5}
\cmidrule(lr){6-7} \cmidrule(lr){8-9}
Relation
& Occ. & Type & Occ. & Type
& Occ. & Type & Occ. & Type \\
\midrule
Alternation
& 21 & 4 & 30 & 3 & 16 & 2 & 30 & 3 \\
Background
& 70 & 8 & 16 & 3 & 97 & 8 & 18 & 5 \\
Background-inverse
& 15 & 4 & -- & -- & 26 & 6 & -- & -- \\
Commentary
& 32 & 4 & 9 & 3 & 24 & 3 & 6 & \underline{1} \\
Concession
& \textbf{130} & \textbf{16} & 41 & 12
& \textbf{121} & \textbf{15} & 28 & 11 \\
Condition
& 79 & 10 & 12 & 2 & 67 & 7 & 16 & 2 \\
Consequence
& 3 & 2 & 18 & 3
& \underline{1} & \underline{1} & 18 & 2 \\
Continuation
& 47 & 8 & 38 & 12 & 66 & 10 & 37 & 11 \\
Contrast
& 79 & 8 & 14 & 5 & 79 & 7 & 16 & 6 \\
Detachment
& 31 & 3 & 34 & 5 & 23 & 2 & 31 & 5 \\
Elaboration
& 28 & 5 & 6 & 3 & 33 & 4 & 10 & \underline{1} \\
Evidence
& 14 & 2 & 5 & \underline{1}
& 19 & 3 & 3 & \underline{1} \\
Explanation
& 77 & 11 & 17 & 4 & 107 & 11 & 16 & 4 \\
Explanation*
& 96 & 10 & \underline{1} & \underline{1}
& 84 & 12 & 2 & 2 \\
Flashback
& 4 & \underline{1} & 20 & 3
& 14 & \underline{1} & 23 & 3 \\
Goal
& 13 & 2 & \textbf{73} & \textbf{18}
& 7 & 2 & \textbf{78} & \textbf{19} \\
Narration
& 99 & 10 & 14 & 3 & 112 & 10 & 12 & 3 \\
Parallel
& \underline{1} & \underline{1} & 17 & 5
& 14 & 7 & 15 & 3 \\
Rephrasing
& 12 & 2 & 7 & 3
& \underline{1} & \underline{1}
& \underline{1} & \underline{1} \\
Result
& 30 & 5 & 38 & 16 & 21 & 4 & 43 & 17 \\
Result*
& 15 & 4 & 18 & 4 & 21 & 5 & 17 & 3 \\
Summary
& 25 & 8 & 19 & 4 & 30 & 6 & 22 & 3 \\
Temploc
& 82 & 13 & 5 & \underline{1}
& 94 & 11 & \underline{1} & \underline{1} \\
Temporal
& 3 & \underline{1} & -- & --
& \underline{1} & \underline{1} & -- & -- \\
\midrule
Total
& \textbf{1006} & 116 & \textbf{452} & 103
& \textbf{1078} & 114 & \textbf{443} & 101 \\
\bottomrule
\end{tabular}
\caption{Distribution of discourse-relation occurrences and distinct connective types in the polysemous (Poly.) and monosemous (Mono.) subsets of the Comment and Press corpora. Occ. denotes occurrences and Type the number of distinct connective types associated with each relation. Bold marks the highest value and underlining the lowest nonzero value in each column, excluding totals. Total type counts are computed separately within each subset and are not necessarily the sum of the per-relation counts, as a connective type may express several relations.}
\label{tab:relation-distribution}
\end{table*}

%% file: tab/llm_report.tex
\begin{table*}[t]
\centering
\small
\setlength{\tabcolsep}{8pt}
\renewcommand{\arraystretch}{1.12}
\begin{tabular}{llrrrrrr}
\toprule
& & \multicolumn{3}{c}{Zero-shot}
  & \multicolumn{3}{c}{Relation-guided zero-shot} \\
\cmidrule(lr){3-5}
\cmidrule(lr){6-8}
Corpus & Model & Precision & Recall & F1
               & Precision & Recall & F1 \\
\midrule

\multirow{4}{*}{\textit{Comment}}
& DeepSeek V4 Flash
& \textbf{0.41} & 0.39 & 0.34
& \textbf{0.74} & \textbf{0.72} & \textbf{0.70} \\
& Gemma 4 31B-it
& 0.38 & \textbf{0.41} & \textbf{0.35}
& 0.69 & 0.67 & 0.65 \\
& Mistral 24B instruct
& \underline{0.27} & \underline{0.32} & \underline{0.27}
& 0.68 & 0.60 & 0.59 \\
& GPT-OSS 120B
& 0.40 & 0.37 & 0.34
& \underline{0.64} & \underline{0.56} & \underline{0.55} \\

\midrule
\multirow{4}{*}{\textit{Press}}
& DeepSeek V4 Flash
& 0.42 & 0.38 & 0.34
& \textbf{0.77} & \textbf{0.73} & \textbf{0.72} \\
& Gemma 4 31B-it
& \textbf{0.43} & \textbf{0.40} & \textbf{0.35}
& 0.73 & 0.68 & 0.68 \\
& Mistral 24B instruct
& \underline{0.34} & \underline{0.33} & \underline{0.29}
& 0.72 & 0.63 & 0.63 \\
& GPT-OSS 120B
& 0.36 & 0.36 & 0.33
& \underline{0.70} & \underline{0.56} & \underline{0.55} \\

\bottomrule
\end{tabular}
\caption{Macro-averaged performance in zero-shot and
relation-guided zero-shot, where candidate relations are indicated
for the target connective. Scores cover relations with positive
gold support: 23 in Comment and 22 in Press.
Bold and underlined values indicate the highest and lowest scores
for each metric within each corpus and setup.}
\label{tab:model-results}
\end{table*}

%% file: appendix.tex
\appendix

\section{Examples of Manner}
\label{app:manner}

The following examples illustrate occurrences of \textit{en}
annotated as expressing \textit{Manner}. Since this relation
falls outside our inventory, these instances received the
label \textit{Other}. The target connective appears in bold,
and the original spelling and punctuation are preserved.

\paragraph{Press}

\begin{enumerate}
    \item Un enseignant de français d'un collège charentais
    a été suspendu à titre provisoire, lundi 10 décembre,
    après avoir demandé à des élèves de 3e d'écrire une
    rédaction \textbf{en} se mettant dans la peau d'un
    jeune suicidaire.

    \item Nasrallah répond \textbf{en} accusant l'opposition
    syrienne de " refuser le dialogue ", et en disant tout
    le bien qu'il pense du régime syrien.

    \item Au-delà même de la sécurité, IBM envisage une
    exploitation de ces prochains logiciels à des fins de
    marketing pour répondre par exemple à l'envie des grands
    distributeurs de connaître les désirs de leurs clients
    sans que ceux-ci aient à les exprimer. " Il sera possible,
    \textbf{en} interprétant par exemple les mouvements
    d'hésitation d'une personne dans un rayon, de déduire
    qu'elle a besoin d'informations supplémentaires ",
    indique M. Sekkaki.
\end{enumerate}

\paragraph{Comments}

\begin{enumerate}
    \item On constante que : le maintient de l'euro fait
    basculer les pays européens dans une dictature qui ne
    dit pas son nom l'euro n'a jamais commencé de remplacer
    le dollar (3 fois moins d'euros que de dollars dans la
    part des échanges internationaux) les Etats-Unis font
    tout pour que la monnaie qui est censée concurrencer le
    dollar n'explose pas, \textbf{en} s'invitant dans les
    sommets européens et ordonnant aux Allemands de payer
    pour les Grecs les Etats-Unis souhaitent la création
    d'une monnaie commune européenne depuis au moins 1965
    l'euro est le ciment sans lequel tout le glacier
    géopolitique américain en Europe élaboré depuis Yalta,
    Potsdam et Téhéran pendant la SGM s'effondre

    \item Et inventer une nouvelle manière de gouverner,
    \textbf{en} inversant le processus décisionnel,
    n'est peut-être pas nécessaire, il ne le serait pas si
    on était dirigé par des gens honnètes, mais il semble
    que cela ne soit pas le cas, et comme je suis fan de
    Guillemin, que ça ne l'est jamais été ... Les mots ont
    un sens ...

    \item \textgreater{} soit dit en passant , remettre çà
    en cause en parlant d'un système anar, c'est le truc
    le plus con que tu puisses dire \textbf{en} utilisant
    la langue française, mais passons Le mec veut un
    système qui nie aux gens la possibilité de s'habiller
    comme ils veulent et de manger ce qu'ils souhaitent,
    et que ces deux choses leurs seraient imposées
    (on se demande par qui) mais comme y a écrit "anar"
    en fait c'est bien pour la liberté individuelle ...

    \item Maintenant je peux prendre parti, dire que le
    redditor précèdent pense ainsi et considère que des
    populations qui y vivent sont toutes distinguées ainsi
    puisque il généralise " \textbf{en} affirmant des avis
    comme des faits" (cela vous rappelle quelque chose?)
    et je peux pousser le vice plus loin ...

    \item Tout cela pour dire que la diabolisation faites
    \textbf{en} employant des termes comme "terroristes"
    (référence à Charlie Hebdo) ou "extrémistes religieux"
    marche dans les deux sens ( et est assez futile) ...

    \item Et quand les plats arrivent (déjà t' attends pas
    que la cuisine ait fait les plats de tous les gens
    qui t'accompagnent), tu peux te concentrer sur la
    nourriture, \textbf{en} prenant ton temps ou pas ...
\end{enumerate}

\clearpage

\newcommand{\connphasefigure}[3]{%
\begin{figure*}[p]
    \centering
    \begin{minipage}{0.48\textwidth}
        \centering
        \includegraphics[width=0.8\linewidth,height=0.65\textheight,keepaspectratio]
        {appendix/mc_conn/#1_comment_connective_agreement.pdf}
        \par\smallskip
        (a) Comment
    \end{minipage}
    \hfill
    \begin{minipage}{0.48\textwidth}
        \centering
        \includegraphics[width=0.8\linewidth,height=0.65\textheight,keepaspectratio]
        {appendix/mc_conn/#1_press_connective_agreement.pdf}
        \par\smallskip
        (b) Press
    \end{minipage}
    \caption{Connective identification agreement in #2.}
    \label{#3}
\end{figure*}
}

\begin{figure*}[p]
\noindent\begin{minipage}{\textwidth}
\normalfont\normalsize
\section{Inter-Annotator Agreement}
\label{app:annotation-agreement}
\par
\end{minipage}
\par\medskip
\begingroup
\centering
\small
\setlength{\tabcolsep}{5pt}
\begin{tabular}{l r cc cc}
\toprule
& & \multicolumn{2}{c}{Comment} & \multicolumn{2}{c}{Press} \\
\cmidrule(lr){3-4} \cmidrule(l){5-6}
Sample & Support &
\multicolumn{1}{c}{Connective} &
\multicolumn{1}{c}{Relation} &
\multicolumn{1}{c}{Connective} &
\multicolumn{1}{c}{Relation} \\
\cmidrule(lr){3-3} \cmidrule(lr){4-4}
\cmidrule(lr){5-5} \cmidrule(l){6-6}
& & $\kappa$ / Agreement & $\kappa$ / Agreement &
    $\kappa$ / Agreement & $\kappa$ / Agreement \\
\midrule
Polysemous 1 & 300 &
0.273 / 74.00 & 0.693 / 72.41 &
0.567 / 90.33 & 0.568 / 60.00 \\

Polysemous 2 & 400 &
0.585 / 84.75 & 0.618 / 64.44 &
0.640 / 88.75 & 0.635 / 66.12 \\

Polysemous 3 & 350 &
0.717 / 92.00 & 0.621 / 64.62 &
0.734 / 91.43 & 0.656 / 68.04 \\

Polysemous 4 & 350 &
0.718 / 91.43 & 0.596 / 62.36 &
0.829 / 94.28 & 0.776 / 79.26 \\

Monosemous & 513 &
0.604 / 91.23 & 0.872 / 88.10 &
0.691 / 91.81 & 0.885 / 89.37 \\
\bottomrule
\end{tabular}
\captionof{table}{Inter-annotator agreement across annotation samples and corpora. Each cell reports Cohen's $\kappa$ followed by observed agreement (\%).}
\label{tab:iaa-detailed}
\par
\endgroup
\par\bigskip
    \noindent\begin{minipage}{\textwidth}
    \normalfont\normalsize

Figure~\ref{fig:conn-pilot} presents agreement in the initial phase.
Figures~\ref{fig:conn-poly1}--\ref{fig:conn-mono} present the
subsequent phases, with Comment and Press shown side by side.
    \par
    \end{minipage}
    \par\medskip
    \centering
    \includegraphics[width=0.45\textwidth,height=0.32\textheight,keepaspectratio]{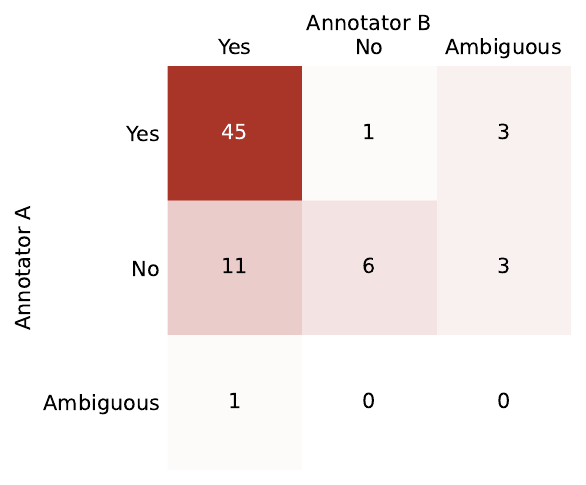}
    \caption{Connective identification agreement in the initial phase.}
    \label{fig:conn-pilot}
\end{figure*}

\connphasefigure{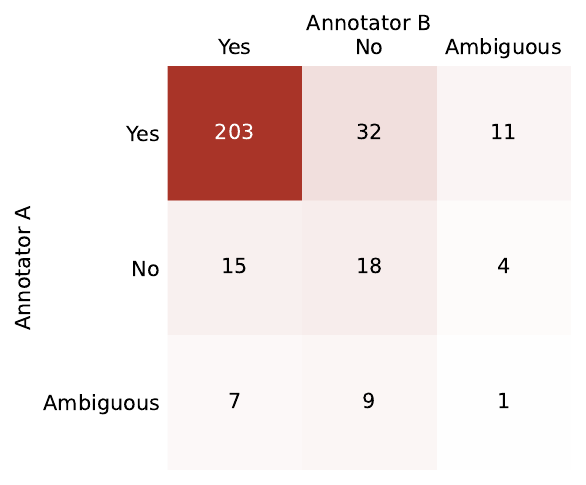}
    {the first polysemous phase}
    {fig:conn-poly1}

\connphasefigure{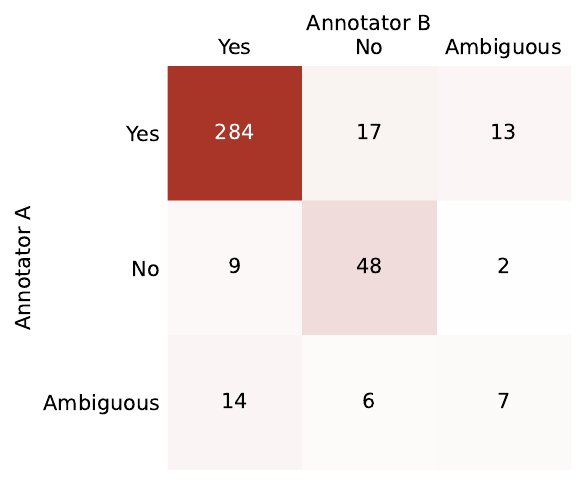}
    {the second polysemous phase}
    {fig:conn-poly2}

\connphasefigure{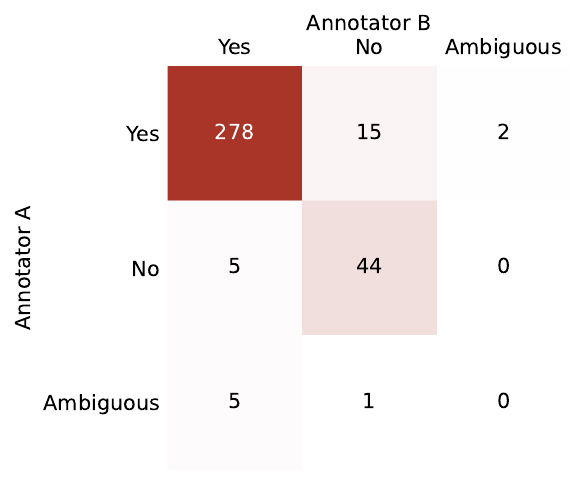}
    {the third polysemous phase}
    {fig:conn-poly3}

\connphasefigure{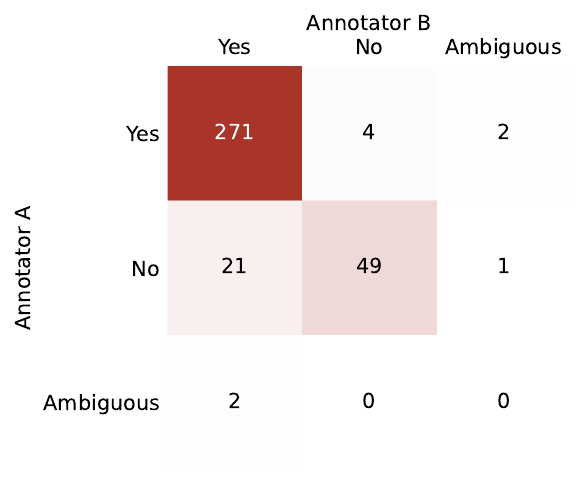}
    {the fourth polysemous phase}
    {fig:conn-poly4}

\twocolumn[{
\begin{minipage}{\textwidth}
    \centering
    \begin{minipage}{0.48\textwidth}
        \centering
        \includegraphics[width=0.8\linewidth,height=0.28\textheight,keepaspectratio]
        {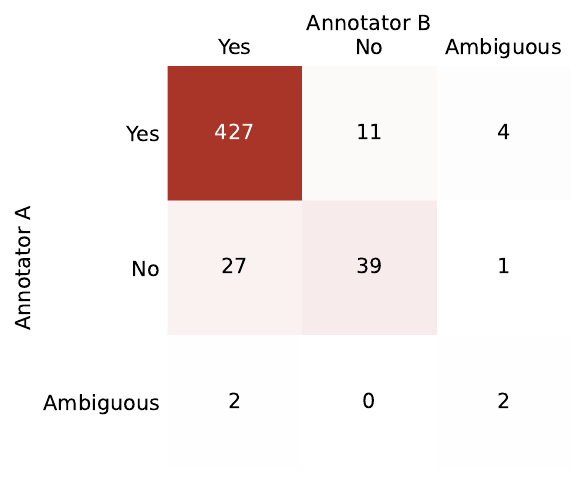}
        \par\smallskip
        (a) Comment
    \end{minipage}
    \hfill
    \begin{minipage}{0.48\textwidth}
        \centering
        \includegraphics[width=0.8\linewidth,height=0.28\textheight,keepaspectratio]
        {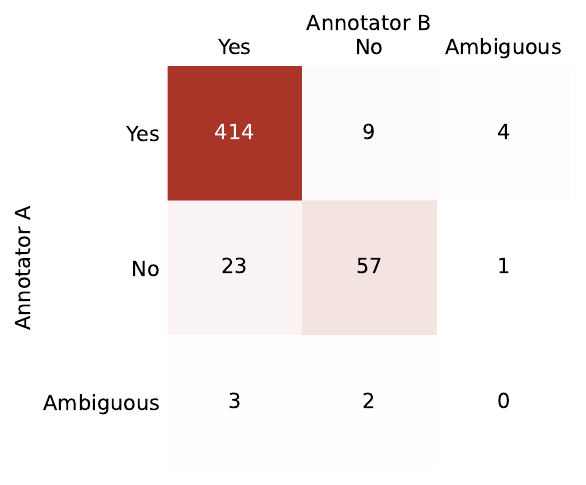}
        \par\smallskip
        (b) Press
    \end{minipage}
    \captionof{figure}{Connective identification agreement in the monosemous phase.}
    \label{fig:conn-mono}
\end{minipage}
\par\medskip
}]

\section{Experiments}
\subsection{Prompts}
\label{app:prompts}

The following text reproduces the baseline prompt using
an example containing \textit{mais}.

\begin{quote}
\small\raggedright
Identifie la relation discursive exprimée par le connecteur
placée entre les balises [MARKER] [/MARKER] dans le contexte
indiqué.

Les relations possibles sont :
["alternation", "background", "background-inverse",
"commentary", "concession", "condition", "consequence",
"continuation", "contrast", "detachment", "elaboration",
"evidence", "explanation", "explanation*", "flashback",
"goal", "narration", "parallel", "rephrasing", "result",
"result*", "summary", "temploc", "temporal"]

Connecteur : mais

Contexte : C'est optimisé pour le français,
[MARKER] mais [/MARKER] ça marche aussi très bien pour
l'anglais, l'allemand, et la programmation ...

Renvoie une seule relation discursive parmi toutes
les relations proposées.
\end{quote}

For the augmented condition, we inserted the following
text immediately before the final instruction.

\begin{quote}
\small\raggedright
Ce connecteur peut être associé aux relations suivantes :
["contrast", "concession"]

Cette information constitue une indication supplémentaire
et ne constitue pas une contrainte sur la réponse.
\end{quote}

\clearpage

\clearpage
\begin{table*}[p]
\noindent\begin{minipage}{\textwidth}
\normalfont\normalsize
\section{Model Performance by Relation}
\label{app:model-relation-reports}

Tables~\ref{tab:relation-f1-comment} and~\ref{tab:relation-f1-press} report F1 scores by relation in the baseline (Base) and augmented (+LEX) conditions. The augmented condition includes the relations associated with the connective in LEXCONN. Support denotes the number of evaluated gold instances. Relations without gold support are omitted, while predictions of those labels remain counted as errors for the gold relations.
\par
\end{minipage}
\par\medskip
\centering
\small
\setlength{\tabcolsep}{4pt}
\renewcommand{\arraystretch}{1.08}
\begin{tabular}{lrrrrrrrrr}
\toprule
& & \multicolumn{2}{c}{DeepSeek} & \multicolumn{2}{c}{Gemma} & \multicolumn{2}{c}{Mistral} & \multicolumn{2}{c}{GPT-OSS} \\
\cmidrule(lr){3-4} \cmidrule(lr){5-6} \cmidrule(lr){7-8} \cmidrule(lr){9-10}
Relation & Support & Base & +LEX & Base & +LEX & Base & +LEX & Base & +LEX \\
\midrule
Alternation & 51 & \textbf{0.4507} & \textbf{0.6400} & 0.2500 & 0.5682 & 0.3377 & 0.4722 & 0.2889 & 0.4468 \\
Background & 86 & \textbf{0.0784} & \textbf{0.7114} & 0.0652 & 0.6714 & 0.0000 & 0.6713 & 0.0217 & 0.1290 \\
Background-inverse & 15 & 0.0000 & \textbf{0.2857} & 0.0000 & 0.0000 & 0.0000 & 0.0000 & 0.0000 & 0.0000 \\
Commentary & 41 & 0.4156 & \textbf{0.8312} & 0.2667 & 0.7949 & \textbf{0.5316} & 0.7027 & 0.4310 & 0.7143 \\
Concession & 171 & \textbf{0.7014} & \textbf{0.8169} & 0.6667 & 0.8036 & 0.5000 & 0.6902 & 0.6113 & 0.7937 \\
Condition & 91 & 0.6050 & 0.7628 & \textbf{0.6897} & 0.7523 & 0.6148 & \textbf{0.8041} & 0.5776 & 0.6267 \\
Consequence & 21 & 0.0645 & \textbf{0.9000} & \textbf{0.2169} & 0.6500 & 0.0414 & 0.5484 & 0.1159 & 0.6316 \\
Continuation & 85 & 0.2667 & 0.6887 & \textbf{0.6525} & \textbf{0.7050} & 0.1692 & 0.6012 & 0.4769 & 0.6331 \\
Contrast & 93 & 0.6798 & 0.7981 & \textbf{0.6824} & \textbf{0.8000} & 0.6197 & 0.7511 & 0.6320 & 0.7522 \\
Detachment & 65 & 0.0000 & \textbf{0.9268} & \textbf{0.4144} & 0.8986 & 0.0000 & 0.7170 & 0.2785 & 0.9023 \\
Elaboration & 34 & \textbf{0.2453} & \textbf{0.7397} & 0.0333 & 0.4561 & 0.2069 & 0.6000 & 0.1277 & 0.4091 \\
Evidence & 19 & 0.2727 & \textbf{0.7500} & \textbf{0.4250} & 0.7170 & 0.2029 & 0.5581 & 0.3333 & 0.7347 \\
Explanation & 94 & 0.4967 & 0.6238 & 0.5020 & \textbf{0.6842} & 0.4706 & 0.6426 & \textbf{0.6186} & 0.6667 \\
Explanation* & 97 & \textbf{0.2720} & 0.3053 & 0.0000 & \textbf{0.4789} & 0.0000 & 0.4342 & 0.0000 & 0.2903 \\
Flashback & 24 & 0.0000 & \textbf{0.5455} & 0.0000 & 0.3871 & 0.0000 & 0.0800 & 0.0000 & 0.0000 \\
Goal & 86 & 0.8950 & 0.9302 & 0.8977 & \textbf{0.9318} & 0.8627 & 0.8931 & \textbf{0.9193} & 0.9193 \\
Narration & 113 & 0.1527 & \textbf{0.5714} & \textbf{0.3125} & 0.5000 & 0.0000 & 0.3774 & 0.0000 & 0.1538 \\
Parallel & 18 & 0.6154 & 0.7317 & 0.3902 & 0.6538 & 0.4250 & 0.8718 & \textbf{0.8293} & \textbf{0.8947} \\
Rephrasing & 19 & \textbf{0.5128} & \textbf{0.6154} & 0.3889 & 0.5500 & 0.0741 & 0.5000 & 0.1429 & 0.3226 \\
Result & 68 & 0.2444 & \textbf{0.8511} & 0.4628 & 0.7891 & 0.2000 & 0.8205 & \textbf{0.5443} & 0.7545 \\
Result* & 33 & 0.0000 & \textbf{0.7797} & 0.0000 & 0.7308 & 0.0000 & 0.4898 & 0.0000 & 0.5000 \\
Summary & 44 & 0.6565 & 0.7925 & 0.7327 & 0.8485 & \textbf{0.8675} & \textbf{0.8810} & 0.6992 & 0.7304 \\
Temploc & 87 & \textbf{0.2281} & 0.5488 & 0.0000 & \textbf{0.5980} & 0.0000 & 0.5700 & 0.0667 & 0.5851 \\
\midrule
Macro F1 & 1455 & 0.3415 & \textbf{0.7020} & \textbf{0.3500} & 0.6508 & 0.2663 & 0.5946 & 0.3354 & 0.5474 \\
\bottomrule
\end{tabular}
\caption{Per-relation F1 scores on the Comment corpus. Base denotes baseline zero-shot and +LEX denotes zero-shot with LEXCONN relation information. Bold values indicate the highest F1 across models for each relation and condition, including ties; rows containing only zeros are not highlighted. Macro F1 covers the 23 relations with positive gold support.}
\label{tab:relation-f1-comment}
\end{table*}

\clearpage
\begin{table*}[p]
\centering
\small
\setlength{\tabcolsep}{4pt}
\renewcommand{\arraystretch}{1.08}
\begin{tabular}{lrrrrrrrrr}
\toprule
& & \multicolumn{2}{c}{DeepSeek} & \multicolumn{2}{c}{Gemma} & \multicolumn{2}{c}{Mistral} & \multicolumn{2}{c}{GPT-OSS} \\
\cmidrule(lr){3-4} \cmidrule(lr){5-6} \cmidrule(lr){7-8} \cmidrule(lr){9-10}
Relation & Support & Base & +LEX & Base & +LEX & Base & +LEX & Base & +LEX \\
\midrule
Alternation & 46 & 0.2712 & 0.5846 & 0.1455 & \textbf{0.6753} & \textbf{0.3548} & 0.4590 & 0.2791 & 0.4304 \\
Background & 115 & \textbf{0.3179} & \textbf{0.6939} & 0.0984 & 0.5810 & 0.0000 & 0.5955 & 0.0320 & 0.0820 \\
Background-inverse & 26 & 0.0000 & \textbf{0.3492} & 0.0000 & 0.0000 & 0.0000 & 0.2000 & 0.0000 & 0.0000 \\
Commentary & 30 & \textbf{0.4138} & \textbf{0.8148} & 0.3043 & 0.6383 & \textbf{0.4138} & 0.6667 & 0.3333 & 0.7188 \\
Concession & 149 & \textbf{0.6770} & \textbf{0.7975} & 0.6214 & 0.7852 & 0.5407 & 0.6919 & 0.6136 & 0.7855 \\
Condition & 83 & 0.5985 & 0.7349 & \textbf{0.7123} & 0.7876 & 0.6367 & \textbf{0.8125} & 0.5817 & 0.6271 \\
Consequence & 19 & 0.0194 & \textbf{0.8095} & \textbf{0.1707} & 0.6471 & 0.0301 & 0.5714 & 0.1449 & 0.6250 \\
Continuation & 103 & 0.3125 & \textbf{0.7667} & \textbf{0.7135} & 0.7471 & 0.3436 & 0.6890 & 0.4968 & 0.6780 \\
Contrast & 95 & \textbf{0.6515} & \textbf{0.7458} & 0.6273 & 0.7436 & 0.6308 & 0.7236 & 0.6124 & 0.7426 \\
Detachment & 54 & 0.0000 & 0.9515 & \textbf{0.3014} & 0.9725 & 0.0000 & 0.8000 & 0.2424 & \textbf{0.9811} \\
Elaboration & 43 & 0.2059 & \textbf{0.7907} & 0.0656 & 0.5231 & \textbf{0.2118} & 0.7027 & 0.0000 & 0.3636 \\
Evidence & 22 & 0.3778 & \textbf{0.7636} & 0.3168 & 0.5753 & 0.2462 & 0.4898 & \textbf{0.4255} & 0.6429 \\
Explanation & 123 & 0.4778 & 0.7064 & 0.5745 & \textbf{0.7854} & 0.5378 & 0.7704 & \textbf{0.6973} & 0.7782 \\
Explanation* & 86 & \textbf{0.2381} & 0.4031 & 0.0000 & \textbf{0.6338} & 0.0000 & 0.4889 & 0.0000 & 0.4071 \\
Flashback & 37 & 0.0000 & 0.4898 & 0.1000 & \textbf{0.5660} & \textbf{0.1224} & 0.1951 & 0.0000 & 0.1026 \\
Goal & 85 & 0.9318 & 0.9405 & 0.9425 & \textbf{0.9595} & 0.8861 & 0.9250 & \textbf{0.9455} & 0.9383 \\
Narration & 124 & 0.2484 & 0.6484 & \textbf{0.3957} & \textbf{0.6489} & 0.0000 & 0.3830 & 0.0000 & 0.1304 \\
Parallel & 29 & 0.4384 & \textbf{0.7273} & 0.3622 & 0.5349 & 0.3471 & 0.6897 & \textbf{0.5000} & 0.6182 \\
Result & 64 & 0.4074 & \textbf{0.8889} & 0.4640 & 0.7808 & 0.2162 & 0.8472 & \textbf{0.4930} & 0.7126 \\
Result* & 38 & 0.0000 & \textbf{0.8571} & 0.0000 & 0.8060 & 0.0000 & 0.7429 & 0.0000 & 0.5185 \\
Summary & 52 & 0.7669 & 0.8264 & 0.8174 & 0.8421 & \textbf{0.8298} & \textbf{0.9072} & 0.7299 & 0.7903 \\
Temploc & 95 & \textbf{0.1913} & 0.6121 & 0.0000 & \textbf{0.6273} & 0.0208 & 0.5826 & 0.0777 & 0.5026 \\
\midrule
Macro F1 & 1518 & 0.3430 & \textbf{0.7228} & \textbf{0.3515} & 0.6755 & 0.2895 & 0.6334 & 0.3275 & 0.5534 \\
\bottomrule
\end{tabular}
\caption{Per-relation F1 scores on the Press corpus. Base denotes baseline zero-shot and +LEX denotes zero-shot with LEXCONN relation information. Bold values indicate the highest F1 across models for each relation and condition, including ties; rows containing only zeros are not highlighted. Macro F1 covers the 22 relations with positive gold support.}
\label{tab:relation-f1-press}
\end{table*}

\clearpage

%% file: custom.bib
@article{mann,
author = {Mann, William and Matthiessen, Christian and Thompson, Sanda},
year = {1989},
month = {11},
pages = {66},
title = {Rhetorical Structure Theory and Text Analysis},
journal = {Discourse Description: Diverse Linguistic Analyses of a Fund Raising Text},
doi = {10.1075/pbns.16.04man}
}

@inbook{inbook,
author = {Lascarides, Alex and Asher, Nicholas},
year = {2007},
month = {10},
pages = {87-124},
title = {Segmented Discourse Representation Theory: Dynamic Semantics With Discourse Structure},
volume = {3},
isbn = {978-1-4020-5957-5},
journal = {Computing},
doi = {10.1007/978-1-4020-5958-2_5}
}

@article{roze2012lexconn,
  title={LEXCONN: a French lexicon of discourse connectives},
  author={Roze, Charlotte and Danlos, Laurence and Muller, Philippe},
  journal={Discours. Revue de linguistique, psycholinguistique et informatique. A journal of linguistics, psycholinguistics and computational linguistics},
  number={10},
  year={2012},
  publisher={Presses universitaires de Caen}
}

@article{muller2012manuel,
  title={Manuel d’annotation en relations de discours du projet annodis},
  author={Muller, Philippe and Vergez-Couret, Marianne and Pr{\'e}vot, Laurent and Asher, Nicholas and Farah, Benamara and Bras, Myriam and Le Draoulec, Anne and Vieu, Laure},
  journal={.},
  year={2012}
}

@inproceedings{braud-etal-2025-disrpt,
    title = "The {DISRPT} 2025 Shared Task on Elementary Discourse Unit Segmentation, Connective Detection, and Relation Classification",
    author = "Braud, Chlo{\'e}  and
      Zeldes, Amir  and
      Li, Chuyuan  and
      Liu, Yang Janet  and
      Muller, Philippe",
    editor = "Braud, Chlo{\'e}  and
      Liu, Yang Janet  and
      Muller, Philippe  and
      Zeldes, Amir  and
      Li, Chuyuan",
    booktitle = "Proceedings of the 4th Shared Task on Discourse Relation Parsing and Treebanking (DISRPT 2025)",
    month = nov,
    year = "2025",
    address = "Suzhou, China",
    publisher = "Association for Computational Linguistics",
    url = "https://aclanthology.org/2025.disrpt-1.1/",
    doi = "10.18653/v1/2025.disrpt-1.1",
    pages = "1--20",
    ISBN = "979-8-89176-344-9"
}

@article{pery2011corpus,
  title={Le corpus ANNODIS, un corpus enrichi d’annotations discursives [The ANNODIS corpus, a corpus enriched with discourse annotations]},
  author={P{\'e}ry-Woodley, Marie-Paule and Afantenos, Stergos D and Ho-Dac, Lydia-Mai and Asher, Nicholas},
  journal={Traitement Automatique des Langues},
  volume={52},
  number={3},
  pages={71--101},
  year={2011}
}

@inproceedings{sow-etal-2026-relex,
    title = "Relex: A Common Denominator for Connectives and Discourse Relations in {F}rench",
    author = "Sow, Fatou  and
      Toussaint, Yannick  and
      Constant, Mathieu",
    editor = "Choi, Jinho D.  and
      Chen, Yun-Nung  and
      Funakoshi, Kotaro  and
      Emami, Ali",
    booktitle = "Proceedings of the 27th Annual Meeting of the Special Interest Group on Discourse and Dialogue",
    month = aug,
    year = "2026",
    address = "Atlanta, Georgia, USA",
    publisher = "Association for Computational Linguistics",
    url = "https://aclanthology.org/2026.sigdial-1.45/",
    doi = "10.18653/v1/2026.sigdial-1.45",
    pages = "636--648"
}

@article{zufferey2017annotating,
  title={Annotating the meaning of discourse connectives in multilingual corpora},
  author={Zufferey, Sandrine and Degand, Elisabeth},
  journal={Corpus linguistics and linguistic theory},
  volume={13},
  number={2},
  year={2017}
}

@article{lin2014pdtb,
  title={A PDTB-styled end-to-end discourse parser},
  author={Lin, Ziheng and Ng, Hwee Tou and Kan, Min-Yen},
  journal={Natural Language Engineering},
  volume={20},
  number={2},
  pages={151--184},
  year={2014},
  publisher={Cambridge University Press}
}

@inproceedings{scheffler-etal-2019-annotating,
    title = "Annotating Shallow Discourse Relations in {T}witter Conversations",
    author = "Scheffler, Tatjana  and
      Akta{\c{s}}, Berfin  and
      Das, Debopam  and
      Stede, Manfred",
    editor = "Zeldes, Amir  and
      Das, Debopam  and
      Galani, Erick Maziero  and
      Antonio, Juliano Desiderato  and
      Iruskieta, Mikel",
    booktitle = "Proceedings of the Workshop on Discourse Relation Parsing and Treebanking 2019",
    month = jun,
    year = "2019",
    address = "Minneapolis, MN",
    publisher = "Association for Computational Linguistics",
    url = "https://aclanthology.org/W19-2707/",
    doi = "10.18653/v1/W19-2707",
    pages = "50--55"
}

@inproceedings{demirsahin-zeyrek-2014-annotating,
    title = "Annotating Discourse Connectives in Spoken {T}urkish",
    author = "Demir{\c{s}}ahin, Isin  and
      Zeyrek, Deniz",
    editor = "Levin, Lori  and
      Stede, Manfred",
    booktitle = "Proceedings of {LAW} {VIII} - The 8th Linguistic Annotation Workshop",
    month = aug,
    year = "2014",
    address = "Dublin, Ireland",
    publisher = "Association for Computational Linguistics and Dublin City University",
    url = "https://aclanthology.org/W14-4916/",
    doi = "10.3115/v1/W14-4916",
    pages = "105--109"
}

@inproceedings{asher-etal-2016-discourse,
    title = "Discourse Structure and Dialogue Acts in Multiparty Dialogue: the {STAC} Corpus",
    author = "Asher, Nicholas  and
      Hunter, Julie  and
      Morey, Mathieu  and
      Benamara, Farah  and
      Afantenos, Stergos",
    editor = "Calzolari, Nicoletta  and
      Choukri, Khalid  and
      Declerck, Thierry  and
      Goggi, Sara  and
      Grobelnik, Marko  and
      Maegaard, Bente  and
      Mariani, Joseph  and
      Mazo, Helene  and
      Moreno, Asuncion  and
      Odijk, Jan  and
      Piperidis, Stelios",
    booktitle = "Proceedings of the Tenth International Conference on Language Resources and Evaluation ({LREC}'16)",
    month = may,
    year = "2016",
    address = "Portoro{\v{z}}, Slovenia",
    publisher = "European Language Resources Association (ELRA)",
    url = "https://aclanthology.org/L16-1432/",
    pages = "2721--2727"
}

@inproceedings{zeyrek2018multilingual,
  title={Multilingual extension of PDTB-style annotation: The case of TED multilingual discourse bank},
  author={Zeyrek, Deniz and Mendes, Am{\'a}lia and Kurfali, Murathan},
  booktitle={Proceedings of the eleventh international conference on language resources and evaluation (LREC 2018)},
  year={2018}
}

@inproceedings{steinlin-etal-2015-fdtb1,
    title = "{FDTB}1: Rep{\'e}rage des connecteurs de discours en corpus",
    author = "Steinlin, Jacques  and
      Colinet, Margot  and
      Danlos, Laurence",
    editor = "Lecarpentier, Jean-Marc  and
      Lucas, Nadine",
    booktitle = "Actes de la 22e conf{\'e}rence sur le Traitement Automatique des Langues Naturelles. Articles courts",
    month = jun,
    year = "2015",
    address = "Caen, France",
    publisher = "ATALA",
    url = "https://aclanthology.org/2015.jeptalnrecital-court.6/",
    pages = "34--40"
}

@inproceedings{miltsakaki-etal-2004-penn,
    title = "The {P}enn {D}iscourse {T}reebank",
    author = "Miltsakaki, Eleni  and
      Prasad, Rashmi  and
      Joshi, Aravind  and
      Webber, Bonnie",
    editor = "Lino, Maria Teresa  and
      Xavier, Maria Francisca  and
      Ferreira, F{\'a}tima  and
      Costa, Rute  and
      Silva, Raquel",
    booktitle = "Proceedings of the Fourth International Conference on Language Resources and Evaluation ({LREC}`04)",
    month = may,
    year = "2004",
    address = "Lisbon, Portugal",
    publisher = "European Language Resources Association (ELRA)",
    url = "https://aclanthology.org/L04-1386/"
}

@techreport{ollinger:hal-05586346,
  TITLE = {{Distribution du corpus BEL-RL-fr Version 3.2}},
  AUTHOR = {Ollinger, Sandrine},
  URL = {https://hal.science/hal-05586346},
  INSTITUTION = {{ATILF - CNRS - Universit{\'e} de Lorraine}},
  YEAR = {2024},
  HAL_ID = {hal-05586346},
  HAL_VERSION = {v1},
}

@misc{gemmateam2026gemma4,
      title={Gemma 4 Technical Report}, 
      author={Gemma Team},
      year={2026},
      eprint={2607.02770},
      archivePrefix={arXiv},
      primaryClass={cs.CL},
      url={https://arxiv.org/abs/2607.02770}, 
}

@misc{openai2025gptoss120bgptoss20bmodel,
      title={gpt-oss-120b \& gpt-oss-20b Model Card}, 
      author={OpenAI},
      year={2025},
      eprint={2508.10925},
      archivePrefix={arXiv},
      primaryClass={cs.CL},
      url={https://arxiv.org/abs/2508.10925}, 
}

@misc{deepseekai2026deepseekv4,
      title={DeepSeek-V4: Towards Highly Efficient Million-Token Context Intelligence},
      author={DeepSeek-AI},
      year={2026},
}

@inproceedings{mirovsky2026presenting,
  title={Presenting the Prague Discourse Treebank 4.0},
  author={M{\'\i}rovsk{\`y}, Ji{\v{r}}{\'\i} and Synkov{\'a}, Pavl{\'\i}na},
  booktitle={Proceedings of the Fifteenth Language Resources and Evaluation Conference (LREC 2026)},
  volume={11},
  number={16},
  pages={6262--6276},
  year={2026}
}

@article{10.1162/tacl_a_00650,
    author = {Prasertsom, Ponrawee and Jaroonpol, Apiwat and Rutherford, Attapol T.},
    title = {The Thai Discourse Treebank: Annotating and Classifying Thai Discourse Connectives},
    journal = {Transactions of the Association for Computational Linguistics},
    volume = {12},
    pages = {613-629},
    year = {2024},
    month = {05},
    issn = {2307-387X},
    doi = {10.1162/tacl_a_00650},
    url = {https://doi.org/10.1162/tacl_a_00650},
    eprint = {https://direct.mit.edu/tacl/article-pdf/doi/10.1162/tacl_a_00650/2369332/tacl_a_00650.pdf},
}
